\documentclass[11pt]{article}
\usepackage[letterpaper,margin=1in]{geometry}
\usepackage{amsmath,booktabs,graphicx}
\usepackage[hidelinks]{hyperref}
\hypersetup{pdftitle={Building Reliable Enterprise AI Systems},pdfauthor={Alina Khaybullina}}
\title{Building Reliable Enterprise AI Systems\\[5pt]\large Retrieval, Tool Use and Agentic Decisions in Financial Reports}
\author{Alina Khaybullina}
\date{20 December 2026}
\begin{document}
\maketitle
\begin{abstract}
When should a document answering system retrieve more evidence? We evaluate hybrid retrieval on 2,150 table-only or prose-only questions from FinQA and TAT-QA. We then compare fixed and model-directed retrieval with a frozen Qwen3.5-4B. On 32 FinQA questions, direct answers matched two references, tool-assisted answers matched 11 and adding a second page matched 13. The agent never requested more evidence and matched 11. Reversing action labels changed 30 of 32 decisions. On a separate subset of 200 questions, checking for missing terms retained all 11 additional complete evidence sets found by fixed expansion while skipping 55 second pages. This result concerns evidence coverage. On 16 of those questions, a verification-triggered retry doubled token use and left strict agreement unchanged at 8 of 16. The experiments distinguish what the retriever finds, what the model sees and what the calculation establishes.
\end{abstract}
\section{Introduction}
An analyst asks what share of a company's 2015 restructuring programme went towards closing facilities. The search system finds the right page. The model selects two real numbers and divides them correctly. Yet it answers a different question because it chooses the row for all restructuring charges. The worked examples on page 2 show exactly how this happened.

We built a financial document search prototype that records the page retrieved, the evidence passed to the model and the calculation it requested. It combines keyword and semantic search with a locally hosted language model and a restricted arithmetic tool. We tested it on parsed report sections, with separate searches for tables and prose.

The study asks where a system needs more information and where it needs better reasoning. We evaluate how to distribute a search budget across questions, how often the required evidence reaches the model, and when external arithmetic helps. The first two analyses use benchmark retrieval tasks. We use a 32-question pilot to study tool use and routing, then test a rule for evidence expansion on additional pages.

\clearpage
\section*{Three worked examples from the experiment}
Each example uses the same model, Qwen3.5-4B. Direct RAG asks it to answer from the retrieved evidence. Tool-assisted RAG gives it the same evidence and asks it to write a calculation. A local arithmetic tool executes that calculation. The examples were selected after scoring to illustrate three distinct outcomes.

\subsection*{1. Citigroup \quad How much did the allowance increase?}
The search found page 65 of the 2008 report. One sentence gave the consumer loan-loss allowance for both years: USD 12.393 billion in 2007 and USD 22.366 billion in 2008.

\begin{center}
\begin{tabular}{llr}
\toprule
Method & Output from the model & Increase\\
\midrule
Question alone & \texttt{0.0} & 0\%\\
Direct RAG & \texttt{0.804111} & 80.4111\%\\
Tool-assisted RAG & \texttt{(22.366-12.393)/12.393} & 80.4728\%\\
\bottomrule
\end{tabular}
\end{center}
The reference is 80.473\%. Only the calculator answer matches the strict scoring rule. Both retrieval answers pass at one percent relative tolerance. The distinction matters when a business needs a precise figure.

\subsection*{2. Teleflex \quad Which costs belong in the calculation?}
What share of the 2015 restructuring programmes went towards closing facilities? The search found two relevant-looking rows on page 89 of the 2015 report. Amounts are in thousands of dollars.

\begin{center}
\begin{tabular}{lrrr}
\toprule
Row & Facility closures & Total & Share\\
\midrule
2015 restructuring programmes & 231 & 6,304 & 3.66\%\\
All restructuring charges & 474 & 7,819 & 6.06\%\\
\bottomrule
\end{tabular}
\end{center}
The model chose \texttt{474/7819}. Both values appear in the report and the division is correct. The question asks about the first row. Recording the row behind each number tells an engineer where to intervene: the model needs to distinguish the two accounting categories.

\subsection*{3. Entergy \quad How does the reference affect scoring?}
Page 372 of the 2017 report lists net revenue of USD 705.4 million in 2016 and USD 703.1 million in 2017. Both retrieval methods returned their ordinary average:
\[
 (705.4+703.1)/2=704.25\text{ million dollars}.
\]
The benchmark program adds an extra 2 before dividing and expects 705.25. We kept the published scoring target. Both methods therefore count as misses under strict scoring, even though they give the correct arithmetic mean.

\medskip
{\small\textit{Reproduction.} FinQA test indices 463, 427 and 17, respectively, using zero-based indexing.}
\clearpage
\section*{System architecture}
Retrieval-augmented generation (RAG) combines search with answer generation. BM25 and dense search each produce a ranking. Our hybrid retriever combines them before Qwen sees the question and the selected evidence.

\begin{figure}[ht]
\centering\includegraphics[width=\linewidth]{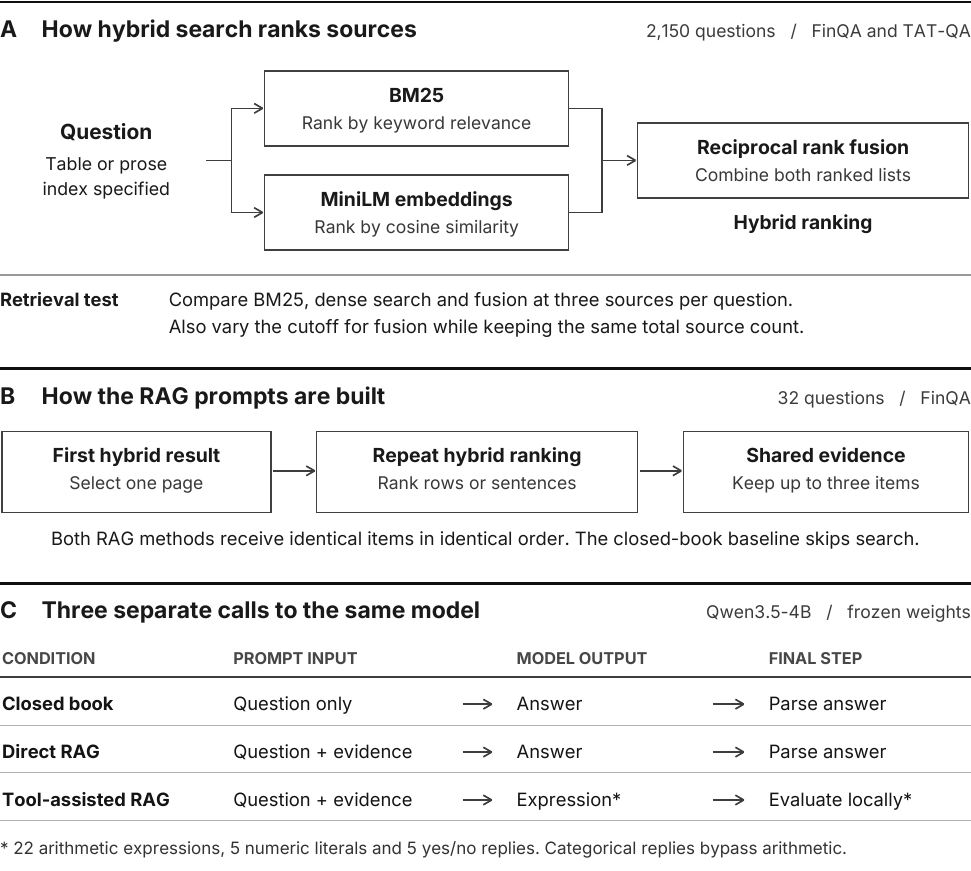}
\caption{Two experiments with different endpoints. Panel A measures whether a source was found. Panels B and C show how the generation pilot uses the first hybrid result to construct prompts for two RAG conditions. Each question also receives a separate closed-book response.}
\label{fig:architecture}
\end{figure}

\noindent\textbf{What stays fixed.} In the initial pilot, both RAG prompts use the same retrieved items. The instruction changes before inference. The external calculator runs after generation. Neither the MiniLM encoder nor Qwen was fine-tuned for this study.
\clearpage
\section{Prior work}
Lewis et al.\ \cite{rag} combined retrieval and generation for knowledge-intensive tasks. FinQA \cite{finqa} supplies financial questions, executable reference programs and supporting items. TAT-QA \cite{tat} annotates the source of financial answers. We construct separate table and prose search tasks from these resources. Source discovery is a derived task, not an official benchmark score.

Program-of-Thoughts prompting \cite{pot} separates program generation from numerical execution. Self-RAG \cite{selfrag} trains a model to decide when to retrieve and to critique outputs. We instead test a frozen model with a single routing decision and compare it with explicit rules. The calculator accepts a restricted arithmetic language. We track which retrieved items contain each numeric magnitude.

Rank fusion \cite{rrf} combines heterogeneous rankings without matching score scales. Work on ranked list truncation \cite{cut} and Adaptive-RAG \cite{adaptive} motivates varying the amount of retrieved context. Our controller couples the cutoffs of several requests. We hold the aggregate number of selected sources fixed within each evidence type, then separately test answer generation at a fixed retrieval depth.

\section{Data and separation of evidence types}
\begin{table}[ht]
\centering
\begin{tabular}{lrrrl}
\toprule
Collection & Table & Prose & Retained & Use\\
\midrule
FinQA development &542&198&740&Select temperature\\
FinQA test &706&283&989&Retrieval and generation sample\\
TAT-QA development &772&389&1,161&External retrieval\\
\bottomrule
\end{tabular}
\caption{Question counts after filtering. The two evaluation collections contain 2,150 retained questions.}
\end{table}

A FinQA question is eligible exactly when all its annotated evidence identifiers have the same prefix, either table or text. We use the TAT-QA answer-source label directly, retaining only table or text. We exclude 143 FinQA development, 158 FinQA test and 507 TAT-QA development questions before computing scores, allocating retrieval slots or sampling model inputs. Their answers do not contribute to any reported outcome. A source can still supply distractor items of the requested type. No evaluated prompt contains both types.

We assume the user or application specifies the search type. Benchmark metadata provides that routing decision here. Consequently the results measure search within a specified modality. We do not claim automatic classification of incoming requests. No company, file identifier or answer annotation is appended to a query. The question may itself contain company information.

The FinQA page key is the path before the PDF suffix. Table rows are serialized with column headers followed by cell values. The first row is also an item. Prose consists of the original pre-table and post-table sentences. TAT-QA uses one table identifier per source, with rows joined by vertical bars or, for prose, the associated paragraphs. A page or section without searchable items of the specified type is omitted from that index. The FinQA test search therefore has 380 table pages and 379 prose pages. TAT-QA has 278 sections per index. The source is the page or section associated with the question. Other sources can also be relevant, particularly when the question relies on an implicit entity or period.

\section{Retrieval and generation}
\subsection{Source ranking and batch allocation}
We score the concatenated items of each eligible source using BM25 with \texttt{BM25Okapi} from \texttt{rank-bm25} 0.2.2 ($k_1=1.5$, $b=0.75$) and lowercase ASCII alphanumeric tokens. Dense scores are maximum item cosine similarities from all-MiniLM-L6-v2 \cite{mini} with 128-wordpiece truncation, attention-masked mean pooling and unit normalisation. We use a quantised ONNX checkpoint. Let $r^B_{ij}$ and $r^D_{ij}$ denote one-based ranks of source $j$ for question $i$. Reciprocal rank fusion and the allocation weights are
\[
 f_{ij}=\frac{1}{60+r^B_{ij}}+\frac{1}{60+r^D_{ij}},\qquad
 w_{ij}=\frac{\exp(\beta f_{ij})}{\sum_\ell\exp(\beta f_{i\ell})}.
\]
Stable input order resolves ties. The scores fuse ranks rather than raw BM25 scores and cosine similarities. The weights encode concentration of retrieval scores. We do not assume they are calibrated probabilities.

A batch of $N$ questions receives $3N$ source slots. Each question starts with one source. The remaining $2N$ slots go to the largest remaining weights from positions two through eight, preserving each ranked prefix. Since weights are nonincreasing within a list, this maximises their selected sum under the stated constraints. Maximising observed hits is a different objective. The fixed comparator keeps the first three sources for each question. This comparison matches counts, leaving token lengths and scoring costs free to vary.

We kept the rank-fusion offset at 60. The inverse temperature $\beta$ affects the allocation of slots across questions, leaving each question's ranking unchanged. We tuned $\beta$ on the retained FinQA development questions, allocating independently within tables and prose and adding the two hit counts. Values 100, 500, 1,000, 2,000, 5,000 and 10,000 yielded 604, 617, 624, 627, 627 and 627 hits. We selected the smallest maximiser, 2,000, and kept it fixed for both evaluation collections. All sources are scored before allocation.

\subsection{Three initial answering conditions}
The generation pilot uses FinQA test only. We take the first occurrence of each page and trimmed, lowercased question pair, exclude the 60 indices used in an earlier pilot (NumPy \texttt{default\_rng(123)}, sampling without replacement from all 1,147 test indices) and draw 16 questions per type without replacement (NumPy seed 1912, tables first). This balanced sample is not representative of the original type frequencies. Questions were selected before inspecting the new model outputs. The underlying collection has informed prior experiments.

\begin{enumerate}
\item \textbf{Closed book.} Qwen3.5-4B receives the question and a direct-answer instruction.
\item \textbf{Direct RAG.} We search the appropriate corpus and take the highest-ranked source. Within it, BM25 and dense retrieval rank individual items, again fused with offset 60. We concatenate up to three retrieved items in order and request a final value.
\item \textbf{Tool-assisted RAG.} The source, items and order are identical to direct RAG. The model receives an expression instruction with one numerical example. It may return an expression or a categorical yes/no response. A restricted local calculator executes the expression.
\end{enumerate}

In this initial comparison, the two RAG conditions use retrieval. After routing, both use the highest-ranked hybrid page and up to three items from it. The top-three \emph{sources} in the retrieval experiment are distinct from the top-three \emph{items on one page} used for generation. Neither adaptive depth nor standalone BM25 or dense retrieval was tested as a separate answering condition.

All three conditions share the same financial analysis system message and Qwen3.5-4B Q4\_K\_M checkpoint \cite{q35}. We use llama.cpp on CPU, a 2,048-token context, a completed empty thinking block, temperature zero, seed 1912 and a 48-token output cap, stopping at the first newline or end marker. Closed book runs first. The direct condition precedes the calculator condition at zero-based sample positions 0 and 3 modulo four. This order reverses at positions 1 and 2. Prefix caching may affect measured times. Timing is machine dependent.

\subsection{Tracing and executing a calculation}
We parse the generated expression as a syntax tree. The interpreter accepts numeric literals, unary negation and addition, subtraction, multiplication and division. Grouping is permitted. It cannot call arbitrary functions or access files. A parse failure or division by zero yields no numeric result. A direct answer is parsed after removing commas and currency symbols denoted by a dollar sign. A trailing percent sign divides the number by 100.

For an expression $e$ and retrieved item $d$, let $L(e)$ be its distinct numeric literals excluding 0, 1 and 100. Let $V(d)$ be the unsigned decimal magnitudes extracted from $d$ after comma removal. We retain the item identifiers
\[
 M(v)=\{d:v\in V(d)\},\quad v\in L(e).
\]
We call an expression anchored if $L(e)$ is nonempty and every $M(v)$ is nonempty. A valid categorical answer has no arithmetic anchor. This diagnostic is deliberately weak. A year can match a value, a magnitude can be assigned the wrong sign, and two units can share a number. An anchor is not proof of attribution.

An exploratory fallback selects the calculator output when anchored and the direct RAG answer otherwise. It uses both generated outputs, so its computational budget exceeds that of either individual arm. It has no access to the reference value. This rule was added after choosing the trial design and requires independent validation.

\subsection{Outcomes and uncertainty}
Source coverage is the fraction of questions whose originating source appears in the selected prefix. Complete evidence coverage requires the originating page to be selected and every annotated FinQA item ID to appear among the retained items on that page. Answer matches use absolute tolerance $10^{-5}$ against the supplied execution result or exact categorical equality. Missing values count as unmatched. A secondary analysis uses the larger of $10^{-5}$ and one percent of the absolute target. These are custom end-value metrics. The percentage instruction asks for fractions even though some benchmark programs use percentage points. No reference-dependent rescaling is applied.

For source coverage we resample source clusters with replacement 2,000 times and recompute allocation in each draw. Each cluster contains all eligible questions from an originating page or section. The candidate pool remains fixed. Intervals are paired, percentile-based and pointwise. Repeated issuers may link multiple pages. For generation we give paired counts and exact two-sided sign tests on discordant outcomes. These descriptive tests assume independent question pairs and are not multiplicity adjusted.
\section{Retrieval results}
\begin{table}[ht]
\centering
\begin{tabular}{llrrrrr}
\toprule
Corpus & Type & $N$ & BM25 & Dense & Fusion & Adaptive fusion\\
\midrule
FinQA & Table &706&61.19&67.42&75.50&77.05\\
FinQA & Prose &283&85.16&86.57&91.52&92.58\\
TAT-QA & Table &772&69.95&63.73&73.70&77.33\\
TAT-QA & Prose &389&84.83&82.01&88.17&88.95\\
\bottomrule
\end{tabular}
\caption{Originating-source coverage (\%). Each row has its own index and budget. The first three methods use fixed depth three. Adaptive depth averages three.}
\end{table}

At fixed depth three, hybrid retrieval covers more originating sources than either constituent method in each group. At depth one, the cutoff relevant to the generation pilot, BM25, dense search and fusion find the originating page for 317, 362 and 392 of 706 FinQA table questions, respectively. The corresponding prose counts are 191, 198 and 213 of 283. These full-set retrieval results do not establish an advantage in final answer accuracy. Adaptive fusion adds 11 FinQA table hits, three FinQA prose hits, 28 TAT-QA table hits and three TAT-QA prose hits. Its largest absolute change occurs in TAT-QA tables. Of the 772 questions, 42 gain their source and 14 lose it. A source ranking can appear accurate at depth three while omitting the relevant source at depth one. The difference is especially important when the answer model uses a single page.

\begin{table}[ht]
\centering
\begin{tabular}{llrrrr}
\toprule
Corpus & Type & Fixed & Adaptive & Change (pp) & 95\% interval (pp)\\
\midrule
FinQA & Table &533&544&1.56&$[-0.15,3.29]$\\
FinQA & Prose &259&262&1.06&$[-0.39,2.95]$\\
TAT-QA & Table &569&597&3.63&$[1.82,5.47]$\\
TAT-QA & Prose &343&346&0.77&$[-0.77,2.13]$\\
\bottomrule
\end{tabular}
\caption{Numbers of questions covered and paired changes. Only the TAT-QA table interval excludes zero.}
\end{table}

\paragraph{Batch and temperature sensitivity.}
Averaging over 50 permutations split into batches of eight yields 76.92\% and 92.69\% on FinQA tables and prose, and 77.23\% and 88.54\% on TAT-QA. At batch size 32 the four rates are 77.13\%, 92.64\%, 77.47\% and 88.74\%. At the lowest inverse temperature of 100, adaptive fusion loses six FinQA table hits relative to fixed fusion. TAT-QA tables retain a positive difference across all six settings. A fixed cutoff of five achieves 642 TAT-QA table hits, exceeding the adaptive policy's 597 while spending more source slots.

\subsection{Where does evidence disappear?}
\begin{table}[ht]
\centering
\begin{tabular}{lrrrr}
\toprule
FinQA & Known page & First page & Fixed three & Adaptive three\\
\midrule
Table, 706 questions &555&338&445&457\\
Prose, 283 questions &228&169&209&211\\
\bottomrule
\end{tabular}
\caption{Questions with all reference items in the top three within the correct page. The three search conditions also require that page to be selected.}
\end{table}

The known-page diagnostic ranks items inside the supplied originating page. For a source list we intersect the source hit with that indicator, which is equivalent to retaining up to three fusion-ranked items independently on every selected page. This calculation does not ask a generator to choose among distractor pages. With the first page only, complete table evidence falls from 555 to 338 questions. For prose it falls from 228 to 169. Even on a known page, within-page fusion is not always best. BM25 alone retrieves 564 complete table sets, nine more than fusion. Dense retrieval alone covers 228 prose sets, tying fusion.

\begin{figure}[ht]
\centering
\includegraphics[width=\linewidth]{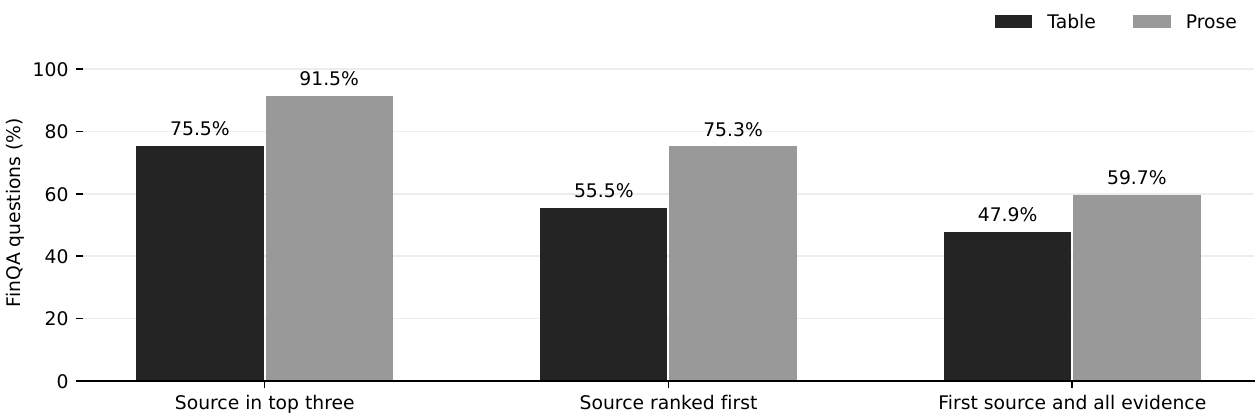}
\caption{FinQA coverage from the same question denominators. Finding a page and selecting all annotated evidence are separate conditions.}
\end{figure}
\section{Answering from retrieved evidence}
The pilot contains 32 questions from 31 pages. The top-ranked source is correct for nine table questions and ten prose questions. Complete annotated evidence reaches the model on eight questions of each type. All 96 responses were parseable. Of the 32 calculator-condition responses, 22 contained arithmetic, five were bare numbers and five were categorical replies. Ten of the 11 strict matches in this condition involved arithmetic and one was a bare number. No response reaches the output cap. The raw response log records 96 generations, one per question and condition.

\begin{table}[ht]
\centering
\begin{tabular}{lrrrrr}
\toprule
Protocol & Table & Prose & Overall & Strict (\%) & Relaxed\\
\midrule
Closed book &0&0&0/32&0.00&0/32\\
Direct RAG &1&1&2/32&6.25&7/32\\
Tool-assisted RAG &4&7&11/32&34.38&12/32\\
\bottomrule
\end{tabular}
\caption{Agreement with the FinQA execution reference. Each evidence type has 16 questions. Relaxed agreement uses a one-percent relative tolerance with the original absolute floor.}
\end{table}

Tool-assisted RAG gains ten strict matches relative to direct RAG and loses one. The net change is nine of 32, or 28.13 percentage points (exploratory exact paired $p=0.0117$). The direct versus closed-book comparison gains two and loses none ($p=0.50$). Relaxing the numeric tolerance reduces the calculator advantage over direct RAG to five of 32. At this tolerance seven pairs favour the calculator and two favour direct answering (two-sided exact $p=0.180$). As a sensitivity check, jointly reversing the signs of differences within each source page and enumerating all sign assignments gives the same two $p$-values. The strict result is sensitive to numerical precision.

\begin{figure}[ht]
\centering\includegraphics[width=\linewidth]{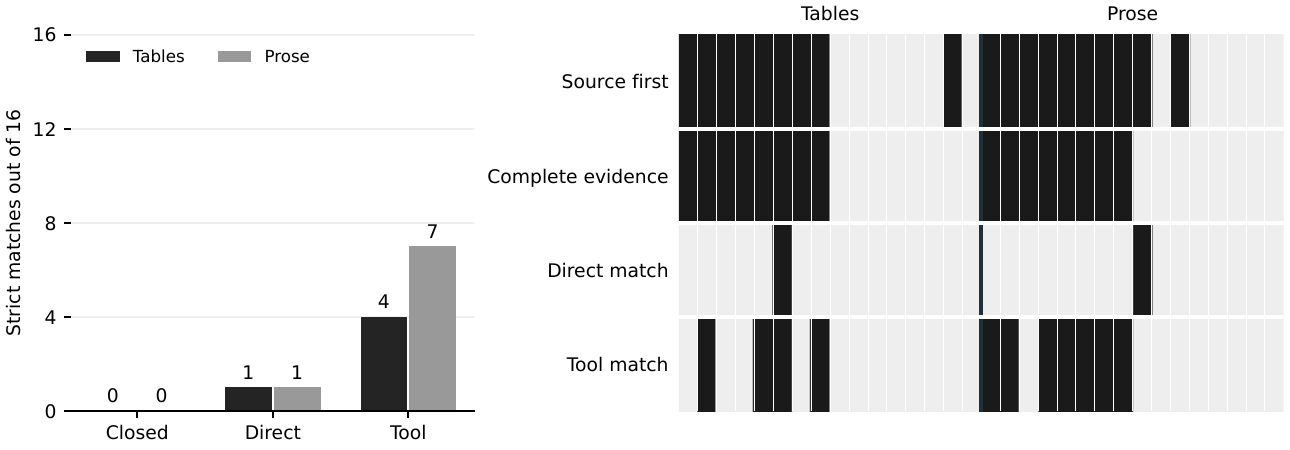}
\caption{Left: strict matches by type. Right: each column is one question, grouped by evidence type and completeness. Dark cells indicate that the condition holds. The same questions appear in each row.}
\end{figure}

\paragraph{Evidence completeness.}
On the 16 questions with all annotated items present, direct RAG matches one reference and tool-assisted RAG matches eleven. On the other 16, direct RAG matches one and tool-assisted RAG matches none. These post-retrieval groups differ in question difficulty. This association does not identify a causal effect of supplying complete evidence. At relaxed tolerance, direct RAG matches six of the complete cases and tool-assisted RAG matches twelve.

\paragraph{Can the trace select a better answer?}
Twenty-three calculator outputs meet the magnitude anchor criterion. Ten of those match the reference, so a positive anchor alone is weak evidence of answer quality. Selecting the calculator only when anchored yields ten strict matches overall, one fewer than always using the calculator. The anchor provides a useful inspection record, but these data do not justify using it as a release rule.

\paragraph{Resource use.}
Closed-book, direct and calculator protocols consume 2,841, 8,271 and 9,199 prompt tokens and generate 154, 188 and 284 tokens, respectively. Recorded aggregate response times are approximately 66, 157 and 183 seconds on this CPU run. These totals omit model loading and retrieval and include possible prefix reuse. They cannot be converted directly to production charges. The calculator protocol used about 11\% more input tokens than direct RAG because of its longer instruction.
\clearpage
\section{When should the system retrieve more evidence?}
\subsection{Fixed expansion and a bounded agent}
We extended the same 32-question pilot with two policies. Fixed expansion appends up to three items from the second page in the hybrid ranking. This page can come from another company. We concatenate its entries after the original items without page markers. The expression prompt, arithmetic interpreter and model remain fixed.

In the agentic condition, a separate greedy Qwen call first reads the question and initial evidence. It chooses among using the current items, appending up to three more from the same page, adding the second-ranked page or abstaining. The application executes that choice once. The agent has no access to relevance labels or target values. It cannot rewrite the query or revise its decision. We precompute retrieval options and reuse outputs for identical prompts. Abstention counts as a miss. Tokens include every logical prompt and completion, including cached calls.

\begin{table}[ht]
\centering\small
\begin{tabular}{@{}lrrrr@{}}\toprule
Policy & Strict & At 1\% & Complete & Tokens\\\midrule
Closed book &0&0&---&2,995\\
Direct RAG &2&7&16&8,459\\
One page with tool &11&12&16&9,483\\
Two pages with tool &13&14&21&14,333\\
Agentic routing with tool &11&12&16&17,254\\\bottomrule
\end{tabular}
\caption{Paired development results on 32 questions. Complete counts the evidence available to the workflow, including the initial items seen before abstention.}
\end{table}

Fixed expansion corrected five strict errors and introduced three errors (two-sided exact paired $p=0.727$). Five prompts acquired complete evidence, yielding a net three additional matches in that subset. The agent kept the original evidence 27 times and abstained five times. It never requested another search. Its five abstentions replaced incorrect answers, so strict agreement stayed unchanged while token use rose by 82\% relative to one page with the tool.

\paragraph{Did the agent follow the action descriptions?}
After the first 15 routing calls all chose A, we initiated an exploratory check on all 32 questions. We reversed the labels A through D while preserving description order and the alphabetical list of choices. The model repeated the same letter in 30 cases and kept the same action in only two. Thread settings also changed. This diagnostic raises concern about prompt sensitivity. It cannot establish that a different model or a trained retrieval controller would behave similarly.

\clearpage
\subsection{Checking for missing terms on additional pages}
We next tested whether an observable gap in the evidence could trigger a second lookup. We excluded the originating pages of both earlier generation samples (60 and 32 questions). With NumPy seed 20261220, we permuted eligible questions within type and kept the first question per unused page, taking 100 prose questions followed by 100 table questions. We sampled prose first because sampling tables first left only 99 eligible prose pages. These 200 pages are distinct, but the issuers can overlap. The questions are a subset of the original retrieval benchmark.

The check extracts alphabetic strings of at least four letters and standalone years from 1900 to 2099 after lowercasing the question. We remove a fixed list of general and financial terms, supplied in the code. If any remaining term is absent from the first three items, we append the same second-page items as fixed expansion. This rule requires neither a model call nor access to the annotations. A match on a year cannot establish that a particular number belongs to that year.

\begin{figure}[ht]
\centering\includegraphics[width=\linewidth]{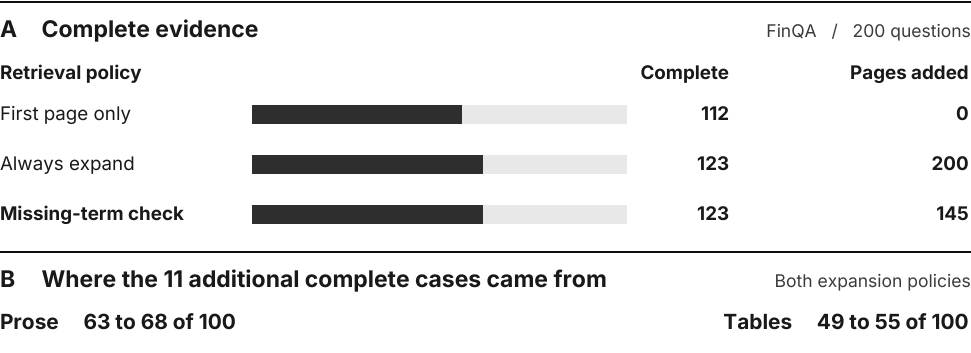}
\caption{Evidence coverage under a common ranking. The rule opened a second page for 65 prose and 80 table questions. Page counts describe the evidence selected from precomputed rankings, not measured search latency.}
\end{figure}

Both expansion policies recovered all 11 cases recoverable by adding these particular second-page items. The rule skipped 55 of 200 additions (27.5\%). Total page selections fell from 400 to 345 (13.75\%). Of 145 expansions, 134 did not move an incomplete set to complete. As the policy only appends items, loss of evidence is impossible by construction. Loss of answer accuracy remains possible.

For context, random expansion of 65 prose and 80 table cases would recover $5(0.65)+6(0.80)=8.05$ of the 11 cases in expectation. Under independent uniform sampling within type, the probability of recovering all 11 is $\binom{65}{5}\binom{80}{6}/[\binom{100}{5}\binom{100}{6}]=0.0277$. This post hoc comparison conditions on the observed recoverable cases. It provides no guarantee of equal coverage on new reports.
\clearpage
\subsection{Verification-triggered retry}
Before scoring, we fixed the answer subset at the first eight questions of each type in the new draw. CPU cost limited the paired test to 16 questions. We generated a one-page and a two-page expression for each. A third policy starts with one page and uses the expanded result if the term check fails, execution fails, or a nontrivial numeric literal lacks a magnitude match in the initial evidence. The check exempts 0, 1 and 100. The retry replaces the original result unconditionally. This is a deterministic check on model output, separate from the agentic routing experiment.

\begin{table}[ht]
\centering\small
\begin{tabular}{@{}lrrr@{}}\toprule
Policy & Strict & At 1\% & Tokens\\\midrule
One page &8/16&8/16&4,576\\
Two pages &8/16&9/16&7,076\\
Verification-triggered retry &8/16&9/16&9,505\\\bottomrule
\end{tabular}
\caption{Additional paired answer test. We charge a retry for both calls when triggered. The first two policies make one logical call each.}
\end{table}

The check triggered 12 retries. Both expansion policies corrected one strict error and introduced one, with the same outcomes on all 16 questions. Retry used 2.08 times the one-page token count. These data provide no evidence of a strict accuracy gain. The small sample cannot establish equivalence.

\paragraph{When extra evidence helps.}
At FinQA test index 839, the initial items lacked the requested years 2007 and 2008. The model returned \emph{no} to a question about growth in matching contributions. With the second page, it generated $(2.6-1.4)/1.4$, matching the reference of 0.85714 within tolerance.

\paragraph{When extra evidence hurts.}
For FinQA test index 424, the question asks for the three-year sum of pipeline volumes. Qwen initially added the total row for 2008, 2007 and 2006, giving $2{,}365+2{,}500+2{,}538=7{,}403$, the benchmark target. The second page came from a 2003 report. The expanded expression included the original totals, a crude oil component already included in them and three totals for 2003--2001. All nine magnitudes occur in the supplied rows. An arithmetic check cannot detect double counting or a change of period.

\paragraph{When extra evidence adds cost.}
At index 228, the missing word \emph{actually} triggered expansion. Both prompts produced $630/700=0.9$, the correct proportion of employees terminated. A missing question word can be irrelevant to the calculation.
\clearpage
\section{Interpretation and limitations}
A buyer comparing these designs should separate three decisions: how many sources to open, which items to pass to the model, and how to compute the final value. A larger source budget does not automatically help a model that reads only the first page. A calculator can repeat a specified operation, but it cannot recover a missing premise. The item trace tests whether a numeric magnitude occurs in the evidence. It cannot show whether the model used that occurrence to compute its answer. In particular, a supported number may belong to a different reporting period.

The source pools contain parsed benchmark pages or sections. They omit native PDF ingestion, table reconstruction, scanned documents, production metadata and access policies. The question-to-index route is supplied. Single-type evaluation does not measure the ability to combine disclosures from different formats. TAT-QA contributes retrieval evidence only. No latency or cost advantage at production scale is established.

The generation experiment has limited power and uses one prompt per condition, one checkpoint and a strict custom value metric. Greedy decoding reduces sampling variation but does not rule out backend differences or pretraining overlap. Matching a result does not validate a reasoning path. The expression instruction includes an example, so the comparison estimates a change in the entire answer protocol, including prompting, formatting and execution. It does not isolate the effect of the calculator alone.

\paragraph{Reproducibility.}
The experiments used local CPU inference with frozen model weights. Recomputing the retrieval summaries reproduced all reported coverage counts. One TAT-QA dense rank changed from fifth to fourth, leaving the evaluated cutoffs unchanged. The answer analysis was checked by rescoring the recorded outputs. Qwen3.5-4B was the only answer generator evaluated. The results have not been independently replicated.
\clearpage
\section{Conclusion}
\textbf{The clearest opportunity was to decide which evidence to pass to the model.} On 200 questions, a missing-term check selected 345 pages instead of 400 and preserved all 123 complete evidence sets available from two pages. Seventy-seven questions still lacked required items. For those cases, changing the arithmetic tool alone cannot supply the missing disclosures.

Both answer tests show why coverage alone is insufficient. On the additional 16 questions, retry corrected one answer and spoiled one. In the original pilot, a second page fixed five answers and spoiled three. The model-directed route used 82\% more tokens than one-page tool use and requested no additional evidence. Its sensitivity to action labels makes this controller unsuitable for unattended routing on the evidence available here.

An enterprise evaluation should record three outcomes for every expansion. Did it recover missing evidence? Did the answer change in the right direction? How many additional tokens did it require? Comparing these outcomes against a fixed expansion policy makes the cost of each retrieval decision visible.
\appendix
\section{Replication details}
\paragraph{Prompts.}
All three conditions share the following system instruction.
\begin{quote}\small
You analyse financial statements. Answer in the reported units. Express percentages as decimal fractions. No commas, currency signs or explanations.
\end{quote}
The direct and closed-book conditions use the following suffix after the question.
\begin{quote}\small
Return only the final numeric result or yes or no. Give at least six decimals when needed.
\end{quote}
The expression condition uses this suffix.
\begin{quote}\small
Call the calculator by returning only an arithmetic expression using numeric literals, + - * / and parentheses, or yes or no. Example: (120-100)/100. Use source values. No equals sign.
\end{quote}
Evidence, when supplied, precedes the question. Items are separated by newlines. No target, file path, ranking score or evidence identifier appears in the prompt. The execution step is external to the model. It is not an API function-calling evaluation.

\paragraph{Audit procedure.}
For each FinQA pilot question, the experiment records include its original index and predicted page. Paired checks verify that both retrieval prompts contain the same evidence, that their type agrees with the evaluation stratum and that no prior pilot index occurs. Source-search records retain the originating rank under each retrieval method. There is no dependence on an external judge to score results. Program matching is not required, and a bare numeric literal is valid even when an arithmetic operation would normally be expected.

\paragraph{Availability.}
The repository locations used to construct the retrieval collections are \url{https://github.com/czyssrs/FinQA} and \url{https://github.com/NExTplusplus/TAT-QA}. The MiniLM checkpoint is from \url{https://huggingface.co/sentence-transformers/all-MiniLM-L6-v2}. The experiment archive records SHA-256 checksums and the inference configuration. Data and weights must be acquired separately. The companion archive contains the routing prompts, the exact exclusion list for question terms, paired outputs and scoring code.

\end{document}